\documentclass[conference]{IEEEtran}
\IEEEoverridecommandlockouts

\usepackage{verbatim}

\usepackage{hyperref}
\usepackage{tikz}
\usepackage{adjustbox}

\usetikzlibrary{
    arrows.meta, positioning
}

\usepackage{enumitem}

\usepackage{cite}
\usepackage{amsmath,amssymb,amsfonts}
\usepackage{algorithm}
\usepackage{algpseudocode}
\makeatletter
\newcommand{\LongState}[1]{\State\parbox[t]{\dimexpr\linewidth-\ALG@thistlm\relax}{\raggedright\strut#1\strut}}
\makeatother
\algrenewcommand{\algorithmiccomment}[1]{\hfill\mbox{$\triangleright$~#1}}
\usepackage{graphicx}
\makeatletter
\def\@IEEEfigurecaptionsepspace{\vskip 4pt\relax\nointerlineskip}
\makeatother
\usepackage{textcomp}
\usepackage{xcolor}
\newcommand{\buf}{\mbox{\textsc{cbuf}}}
\newcommand{\ctr}{\mbox{\textsc{ctr}}}
\usepackage{todonotes}
\usepackage{mparhack}
\presetkeys{todonotes}{size=\tiny}{}
\def\BibTeX{{\rm B\kern-.05em{\sc i\kern-.025em b}\kern-.08em
    T\kern-.1667em\lower.7ex\hbox{E}\kern-.125emX}}
\begin{document}

\title{Fully asynchronous simulation of sparse spiking networks\\
}

\author{
\IEEEauthorblockN{Leo Nguyen, Francisco Ferreira Ruiz, Anand Subramoney}
\IEEEauthorblockA{\textit{Department of Computing, Security and Mathematics} \\
\textit{Royal Holloway, University of London}\\
Egham, United Kingdom \\
\texttt{\{leo.nguyen,francisco.ferreiraruiz,anand.subramoney\}@rhul.ac.uk}}
}

\newcommand{\fcomm}[1]{\textcolor{blue}{FCo: #1}}

\maketitle

\begin{abstract}
Conventional Spiking Neural Network (SNN) simulators use a globally synchronised, time-stepped execution model: neuron states advance in discrete time steps, after which spikes generated during the step are communicated to all connected neurons before subsequent steps proceed. 
This synchronous approach does not fully exploit the sparse and localised connectivity commonly found in SNNs.
A globally synchronised execution model requires all neurons to progress together, even when some groups of neurons have little or no activity.
We propose an alternative approach that instead uses asynchronous execution.
This enables communication and computation to better follow the underlying connectivity structure, reducing unnecessary synchronisation and more effectively exploiting the sparsity in spiking activity.
Our approach preserves the time-stepped dynamics and causality of synchronous simulation while allowing groups to progress independently when their dependencies permit. %
We evaluate the approach on spiking ML inference tasks using models trained to have sparse connectivity providing workloads with different input characteristics and spike patterns .
We demonstrate that our method reduces the simulation time per sample, and shows favourable scaling on a single host with up to 192 cores compared with simulations using NEST, PyTorch and GeNN.
We provide a scaling analysis for variations in time step, firing rate and distribution of work.
\end{abstract}

\section{Introduction}
Most simulators for spiking neural networks (SNNs) advance neuron states in discrete time steps on a shared clock.
This holds for simulators built for computational neuroscience, such as NEST, Brian~2, GeNN and NEST GPU \cite{Gewaltig2007NEST, stimberg2019brian, yavuz2016genn, golosio2021fast}, and for the PyTorch-based libraries used to train SNNs with gradient descent on GPUs, such as snnTorch, Norse and SpikingJelly \cite{eshraghian2023training, pehle2021norse, fang2023spikingjelly}.
In every step each neuron is updated, and any spikes produced must reach its targets before they can be used.
When the simulation is parallelised, this exchange becomes a global synchronisation point.
On a CPU, the neurons are typically divided among threads, and every thread stops at a synchronisation barrier where spikes are exchanged and then the threads resume~\cite{plesser2007efficient}.
Deep learning libraries loop over time steps and update all neurons of a layer together with dense tensor operations on the GPU \cite{eshraghian2023training, fang2023spikingjelly}, so every neuron is updated at every step whether or not it received a spike.
SpikingJelly~\cite{fang2023spikingjelly} can process all time steps of a layer at once by merging them into the batch dimension, but only for stateless modules, while stateful neurons still advance one step after another.
Simulators that model synaptic delays, such as NEST, can update neurons through several steps between exchanges, but only up to the minimum synaptic delay of the whole network~\cite{morrison2005advancing}, after which it advances a single network time for all threads \cite{plesser2007efficient}.
Because NEST allows delays as short as one time step, a single such connection makes every thread stop at every step, whether or not it receives anything from it.
Sparse SNNs rarely resemble that worst case~\cite{fernandez-musoles2019communication}.

For simulating systems of interacting components, parallel discrete-event simulation (PDES) offers an alternative~\cite{fujimoto2001parallel, jafer2013synchronization}.
A PDES model consists of logical processes that share no state and interact only by exchanging timestamped messages~\cite{jafer2013synchronization}.
Each process keeps its own simulation clock, so different processes can advance at different rates without a global clock.
`Conservative' algorithms, such as the Chandy--Misra--Bryant (CMB) algorithm \cite{bryant1977simulation, chandy1979distributeda}, let a process advance only when no message with an earlier timestamp can still arrive, while `optimistic' algorithms, such as Time Warp \cite{jefferson1985virtual}, advance speculatively and roll back when an event arrives out of order.

SNNs are an especially interesting application of PDES, because many of the properties that determine how fast an asynchronous simulation can run are parameters of the model that we can control~\cite{nicol1998scalability, varga2003practical}.
Synaptic delays set the lookahead between groups of neurons, the connectivity pattern and its sparsity determine how many groups depend on each other, and the firing rate sets the message traffic.
All of these can be shaped when the network is designed or trained, for example with sparse rewiring and firing-rate penalties~\cite{bellec2018deep}.

We propose a method, which, inspired by conservative PDES algorithms such as CMB, and has no collective exchange -- each pair of connected groups synchronises according to the minimum delay between them, achieved by reducing the dependencies between neuron groups running on different processing units, such as the cores of a multi-socket machine with non-uniform memory access (NUMA).
This allows groups to progress independently from the rest of the model to a degree that is known before the simulation starts~\cite{chandy1979distributeda, chandy1981asynchronous}.
A spike emitted at step $s$ over a synapse with time delay $d$ is delivered at step $s+d$.
To compute step $t$, a ``group'' of neurons therefore needs messages from groups that have direct connections to it and the spikes emitted up to step $t - \lambda$, where $\lambda$ is the smallest delay on the connections between that particular pair~\cite{lin1990exploiting}.
A group can run ahead of the others whenever the spikes it depends on have already arrived, and waiting is required only when a group needs spikes that its connected groups have not yet produced.
Our simulator preserves the time-stepped dynamics of synchronous simulation by using the same update equations, time step and delays and maintaining causality: each worker waits for all spikes that can affect a step before computing it.
Spikes are therefore applied at the same simulated steps, yielding the same spike trains when floating-point operations are performed in the same order.
Repeated runs of a fixed configuration give identical results regardless of thread timing.

We implement this scheme in Eva (EVent-based Asynchronous simulator), a simulator written in Rust.
In Eva, each group of neurons is owned by a worker, and workers communicate by passing spike messages.
There is no network time: each worker keeps its own step count, and no thread or barrier coordinates the workers.
Each worker publishes an increasing counter recording how far it has sent its spikes.
We explore two types of messaging: (1) event-only messaging, where each consumer uses this counter and the minimum delay of its connection to decide which steps it may compute; and (2) null messaging, where each consumer counts the records it has received (Section~\ref{sec:messages}).
Eva uses a lock-free single-producer, single-consumer queue for each pair of connected workers, so that a spike is an explicit message from a producer to a consumer.
We chose Rust because its ownership rules exclude data races from safe code at compile time, without a garbage collector, while still giving the control over atomic memory ordering and memory layout that the lock-free queues and the progress counters need.

We evaluate our implementation against NEST and mlGeNN on a recurrent network of leaky and adaptive integrate-and-fire neurons (LSNN)~\cite{bellec2018long} on sMNIST, DVS Gesture and the Spiking Heidelberg Digits \cite{lecun1998gradient, amir2017low, cramer2022heidelberg}, with random uniform connectivity and following Dale's law.
This is an unfavourable case for our approach, and it lets us measure the cost of the synchronisation mechanism in isolation.
The networks are trained offline on a GPU, and Eva is used for inference with the trained weights.

In summary, this paper makes the following contributions:
\begin{itemize}[label=--]
    \item An asynchronous execution scheme for time-stepped SNN simulation in which each neuron group advances on per-connection delay bounds instead of a traditional global barrier.
    \item A comparison with NEST and mlGeNN on recurrent networks of leaky and adaptive spiking neurons, evaluating the bottlenecks of both implementations.
    \item An analysis of how synchronisation cost scales with the number of workers in a network, time step and firing rate.
\end{itemize}

\section{Related work}
\label{sec:related}

\paragraph{Reducing synchronisation in SNN simulators}
Besides the simulators discussed in the introduction, Arbor \cite{akar2019arbor} overlaps the spike exchange of one epoch, half the minimum delay long, with the state updates of the next.
Fernandez-Musoles et al.~\cite{fernandez-musoles2019communication} partition the network so that each process exchanges spikes with few others, and Lober et al.~\cite{lober2026exploiting} use the longer delays between cortical areas to communicate between areas less often than within them.
NEST's scaling work reduced the memory and communication volume of each exchange \cite{kunkel2014spiking, jordan2018extremely} but kept one global exchange per minimum-delay interval, and at scale most of the communication time is spent waiting for the slowest process at that exchange \cite{lober2026exploiting}.
These methods make each global synchronisation cheaper or less frequent. 
Our delay-aware partitioning also keeps connections local, and in addition each pair of groups synchronises at its own rate without having global synchronisation.

\paragraph{Parallel discrete-event simulation}
Lookahead, the bound on how soon one process can affect another, is central to the performance of conservative PDES \cite{lin1990exploiting, nicol1998scalability}, and in an SNN it is given by the synaptic delays.
In the CMB algorithm \cite{bryant1977simulation, chandy1979distributeda}, logical processes are connected by static links, and each link delivers timestamped messages in non-decreasing timestamp order, so the last timestamp received on a link bounds all later ones \cite{jafer2013synchronization}.
A process repeatedly takes the message with the smallest timestamp across its input links, and blocks when the link with the smallest bound is empty.
To avoid deadlock in cycles of blocked processes, a process sends null messages, which carry no event and promise that nothing with an earlier timestamp will follow \cite{fujimoto2001parallel}.
The timestamp of a null message is the current time of the process plus its lookahead, and null-message traffic can dominate when lookahead is small relative to the time between events \cite{varga2003practical}.
Our progress counters take the place of null messages: a consumer reads the counter of a producer from shared memory only when it needs a new guarantee, so a silent producer sends nothing through the queues.
With null messages, the consumer instead counts the messages of each step, so their arrival alone tells it that the step is complete.

Optimistic algorithms take the opposite approach: in Time Warp \cite{jefferson1985virtual}, a process executes events as soon as they arrive and saves copies of its state as it goes.
When a message arrives with a timestamp earlier than the time of the process, the process rolls back to a saved state and sends antimessages that cancel the messages it sent in the meantime, and a global virtual time (GVT) below which no rollback can occur lets old states be discarded.
Fujimoto \cite{fujimoto2001parallel} and Jafer et al.~\cite{jafer2013synchronization} survey conservative and optimistic synchronisation.

\paragraph{PDES of SNNs and event-based hardware}
Pimpini et al.\ simulate large SNNs with Time Warp and compare it with time-stepped simulation \cite{pimpini2022speculative, pimpini2022accuracy}, and NeMo \cite{plagge2018nemo} models neuromorphic processors as a PDES model.
Whereas Eva's approach is closer to conservative PDES such as CMB.
DAMNED \cite{mouraud2009simulation} is an event-driven distributed SNN simulator in which each task keeps its own virtual clock and advances conservatively, using the minimal synaptic delay of the network as lookahead and sending its full array of task clocks with every message.
Eva instead uses the lookahead of each connection, and a consumer checks only the counters of its own producers.
These simulators treat each spike as a timestamped event.
Magalh\~{a}es et al.~\cite{magalhaes2020fully} remove the global barrier from NEURON: each neuron tracks the time of its presynaptic neurons and steps, with variable step size, as far as its synaptic delays allow, without speculation.
Eva applies the same principle to groups of neurons in a fixed-step model.
We keep the time-stepped model under which the networks were trained and use the conservative PDES rules to decide when each group may advance.
The order in which workers run can vary at run time, while repeated runs of a fixed configuration produce identical spike rasters.

SpiNNaker \cite{furber2014spinnaker, brown2018spinnaker} exchanges spikes as packets with no global synchronisation of the cores, while Loihi \cite{davies2018loihi} separates its time steps with a barrier between chips.
POETS (Partially Ordered Event Triggered Systems), which grew out of SpiNNaker, distributes a general problem graph over several thousand RISC-V threads per FPGA, which communicate asynchronously through small hardware-brokered packets with no central clock \cite{brownandrew2018distributed, brownandrew2020poets, brown2022nondeterministica}.
Each vertex of the graph reacts to the packets it receives, which makes POETS the closest relative of Eva's workers, and it has been used to emulate neuromorphic architectures \cite{rast2020hardware}.
Like SpiNNaker and POETS, Eva has no global barrier, and it runs on general-purpose multi-core CPUs with deterministic results for a fixed configuration.

\section{Methods}

\subsection{Network model and notation}
We simulate a recurrent network of $N$ spiking neurons in discrete time steps $t=0,1,\dots,T-1$.
Neuron $j$ emits a spike $z^t_{j} \in \{0,1\}$ at step $t$.
A synapse from neuron $k$ to neuron $j$ has a weight $W_{jk}$ and an integer delay of $d_{jk} \ge 1$, measured in steps: a spike emitted at step $s$ takes effect at step $s+d_{jk}$.
We enforce Dale's law by assigning each presynaptic neuron $k$ a fixed excitatory or inhibitory identity: its outgoing weights $W_{jk}$ are all non-negative or all non-positive, respectively.
Input channel $i$ carries a spike train $x_i^t$ and reaches neuron $j$ with weight $W^{\mathrm{in}}_{ji}$ and delay $d_{ji}^{\mathrm{in}} \ge 1$.
The input current of neuron $j$ at step $t$ is:

\begin{equation}
  I_j^t \;=\; \sum_i W^{\mathrm{in}}_{ji}\, x_i^{\,t-d^{\mathrm{in}}_{ji}}
        \;+\; \sum_k W_{jk}\, z_k^{\,t-d_{jk}} .
  \label{eq:current}
\end{equation}

Neurons are leaky integrate-and-fire units, a subset of which have an adaptive threshold \cite{bellec2018long}.
With membrane potential $v_j$ and adaptation variable $b_j$, the dynamics are
\begin{align}
    b_j^t &= \rho b_j^{t-1} + (1-\rho)z_j^{t-1},\\
    A_j^t &= v_{\mathrm{th}} + \beta_j b_j^t,\\
    z_j^t &= H\bigl(v_j^{t-1} - A_j^t\bigr),\\
    v_j^t &= \alpha v_j^{t-1} + (1-\alpha)I_j^t
        - z_j^{t-1}A_j^t.
    \label{eq:adapt}
\end{align}
where $H$ is the Heaviside step function, $\alpha$ and $\rho$ are the decay factors of the membrane potential and of the adaptation, and $\beta_j = 0$ for neurons without adaptation.
After a spike a neuron is refractory for $n_{\mathrm{ref}}$ steps, during which $z_j$ is held at zero.

\subsection{Asynchronous execution model}
\label{sec:execution}
\begin{figure}[htbp]
    \centering
    \includegraphics[width=\linewidth]{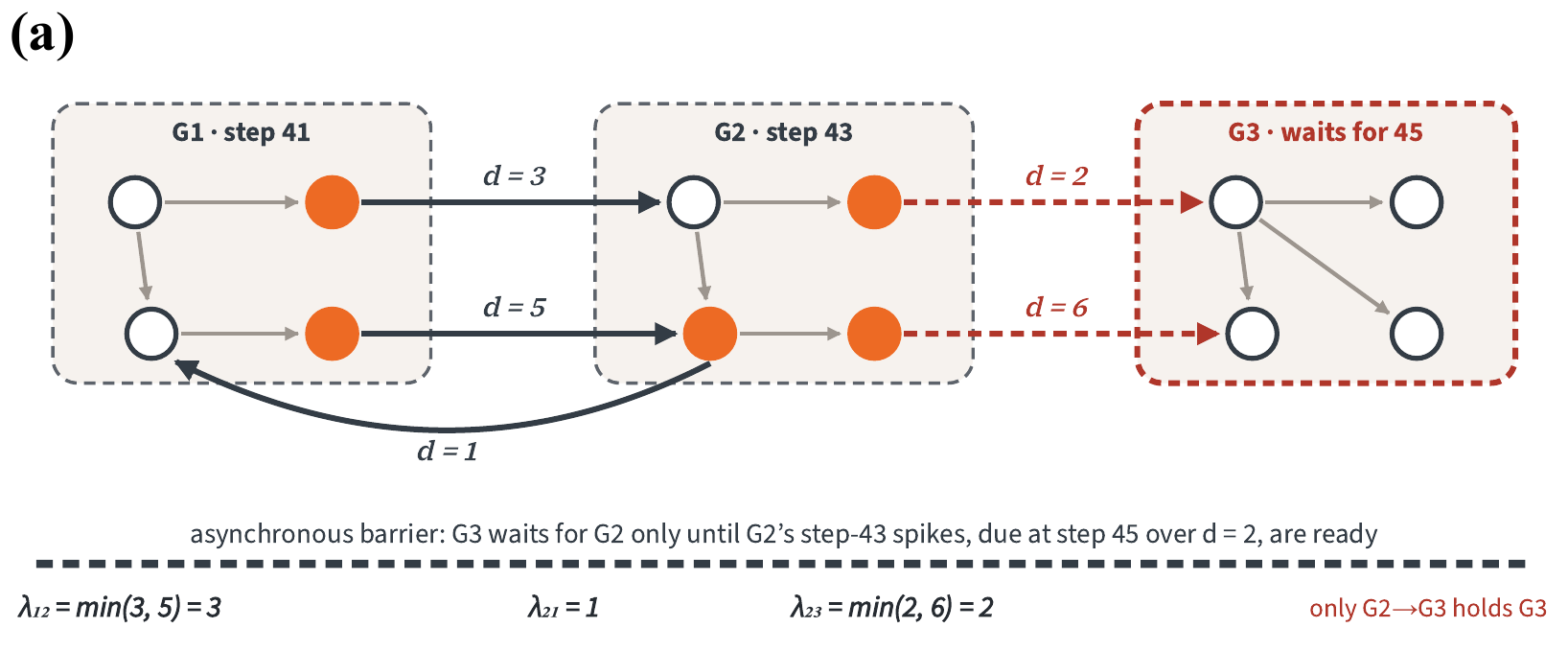}
    \label{fig:model-groups}
\end{figure}

\begin{figure}[htbp]
    \centering
    \includegraphics[width= 0.9\linewidth]{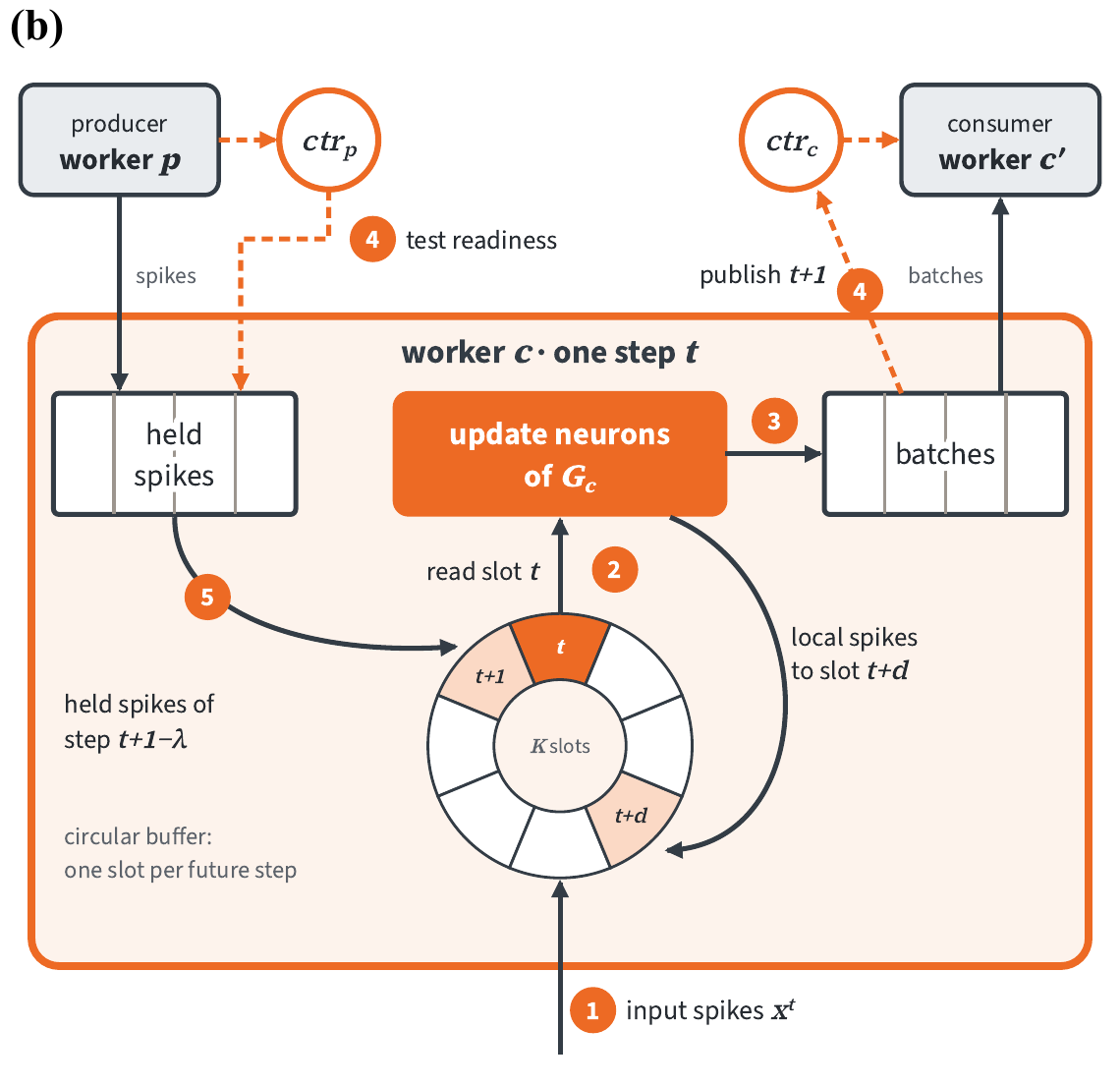}
    \caption{Asynchronous execution model.
    \textbf{(a)} Three groups with their connections and lookaheads $\lambda$.
    $G_1$ and $G_3$ share no synapse and never interact.
    A consumer may run up to $\lambda - 1$ steps ahead of a producer.
    In the state shown, $G_2$ is two steps ahead of $G_1$, and
    $G_3$ is one step ahead of $G_2$; $\ctr{}_{\mathrm{w}}$ is the progress
    counter of worker ${\mathrm{w}}$.
    \textbf{(b)} One step of worker $c$, with one of its producers $p$
    and one of its consumers $c'$.
    Solid arrows carry spikes, and dashed arrows carry progress counters.
    Bold numbers refer to the steps of the worker loop in
    Algorithm~\ref{alg:worker}.
    The figure illustrates event-only messaging.
    With null messaging, progress counters are absent.}
    \label{fig:model}
\end{figure}

\begin{figure}[t]
  \centering
  \includegraphics[width=\linewidth]{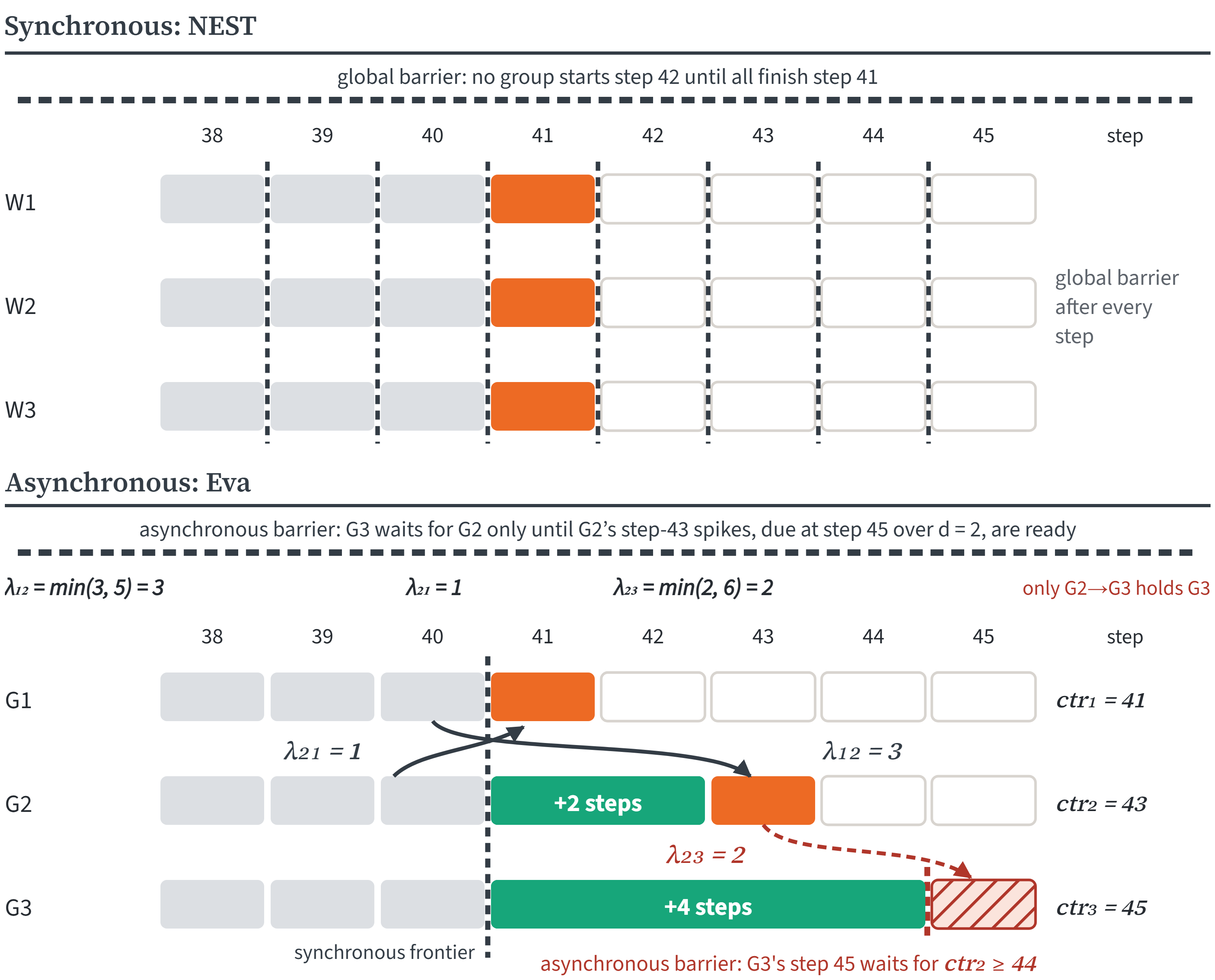}
  \caption{Progress of the three workers from Fig.~\ref{fig:model}a under synchronous and asynchronous execution, counted in whole steps.
Grey steps are complete, orange steps are being computed, and white steps have not started.}
  \label{fig:timeline}
\end{figure}

We split the network into groups of neurons and give each group to a `worker' thread.
Workers exchange spikes through queues, one for each pair of connected groups, and each worker announces how far it has got through a single progress counter, \ctr{}.
A worker computes a step as soon as it knows that every spike that can affect that step has been sent.
This happens in one of two ways depending on the configuration: in event-only messaging, it uses the counters of the groups that send it spikes or; with null messaging, it uses the number of records it has received.
These two configurations are described below.
Fig.~\ref{fig:model}a shows a snapshot of three groups, Fig.~\ref{fig:model}b the data flow within one step, and Fig.~\ref{fig:timeline} the progress of the groups under synchronous and asynchronous execution.
Algorithm~\ref{alg:worker} gives the loop that each worker runs.
The rest of this section describes the groups and their lookahead, the worker loop, the input buffer \buf{}, the progress counters and the queues.

\paragraph{Groups, workers and connections}

The $N$ neurons are divided into $N_{\mathrm{w}}$ groups $G_1, \dots, G_{N_{\mathrm{w}}}$.
We give each group to one worker, which is an operating-system thread pinned to its own processor core.
A worker holds all state of its neurons, and no other thread reads or writes that state.
A synapse is \textit{local} if its two neurons belong to the same group, and \textit{cross} otherwise.
If at least one cross synapse runs from $G_p$ to $G_c$, there is a connection $p \rightarrow c$, with $p$ the producer and $c$ the consumer.
The lookahead of a connection is the smallest delay among those synapses \cite{lin1990exploiting}:
\begin{equation}
  \lambda_{pc} \;=\; \min \bigl\{\, d_{jk} \;:\; k \in G_p,\ j \in G_c,\
      W_{jk} \neq 0 \,\bigr\} \;\ge\; 1 .
  \label{eq:lookahead}
\end{equation}
Two groups with no synapses between them have no connection and never interact.

\paragraph{Worker loop}
Each worker repeats the loop in Algorithm~\ref{alg:worker} for all time steps.
Steps 1, 2 and 5 use the input buffer \buf{}, step 3 builds the outgoing messages, and step 4 exchanges messages and progress counters with the other workers; the following paragraphs describe each of these in turn.
Steps 2 to 4 are interleaved, because a worker updates its neurons in three parts and publishes its progress after each of the first two, as described under progress counters.

\begin{algorithm}[t]
\small
\caption{Loop of worker $c$}
\label{alg:worker}
\begin{algorithmic}[1]
\For{$t = 0, 1, \dots, T-1$}
  \State Add the input spikes $x^t$ to \buf{} \Comment{Step 1}
  \State Read slot $t \bmod K$ of \buf{} \Comment{Step 2}
  \State Update the neurons of the group with Eqs.~\eqref{eq:current} and~\eqref{eq:adapt}
  \LongState{Add the local updates of the neurons that fired to \buf{}}
  \State Clear slot $t \bmod K$
  \LongState{Build the outgoing batches for step $t$ \hspace*{\fill}\mbox{$\triangleright$~Step 3}}
  \Repeat \Comment{Step 4: exchange, without blocking}
    \LongState{Move the batches waiting in the incoming queues to a holding list per connection}
    \LongState{Push outgoing batches into the queues that have room}
    \If{every outgoing batch has been pushed}
      \State Publish $\ctr_c \gets t+1$
    \EndIf
  \Until{$\ctr_c$ is published and Eq.~\eqref{eq:ready} holds for $t+1$, or with null messaging all records due for $t+1$ have arrived}
  \ForAll{connections $p \rightarrow c$ in a fixed order} \Comment{Step 5}
    \LongState{Add the held spikes of step $t+1-\lambda_{pc}$ to \buf{}}
  \EndFor
\EndFor
\end{algorithmic}
\end{algorithm}

\paragraph{Future-input buffer}
Each worker keeps a circular buffer \buf{} of $K$ slots, one for each of the next $K$ steps, and each slot holds one input-current value per neuron of the group.
Slot $t \bmod K$ accumulates the input current of step $t$.
Every contribution is added to the slot of the step at which it takes effect as soon as it is known.
An input spike $x^t_i$ is added to slot $(t+d^{\mathrm{in}}_{ji}) \bmod K$.
When the worker computes step $t$ (step 2 of Algorithm~\ref{alg:worker}), it reads slot $t \bmod K$, updates its neurons and clears the slot.
We choose $K$ as the smallest power of 2 greater than the largest delay $d_{\max}$.
This suffices because no contribution is written more than $d_{\max}$ steps ahead of the step being computed.
How far ahead workers run in practice is discussed with the results in Section~\ref{sec:simulation}.

\paragraph{Progress counters and the readiness rule}
A spike that $G_p$ emits at step $s$ reaches $G_c$ no earlier than step $s + \lambda_{pc}$.
To compute step $t$, consumer $c$ therefore needs all the spikes that $p$ emitted up to step $t - \lambda_{pc}$, and none of the later ones.
Each {producer} $p$ maintains one counter $\ctr_p$, recording the latest step number for which all outgoing spikes have been placed in its queues.
Consumer $c$ may compute step $t$ once the following condition becomes true:
\begin{equation}
  \ctr_p \;\ge\; t - \lambda_{pc} + 1
  \qquad \text{for every connection } p \to c .
  \label{eq:ready}
\end{equation}
This condition maintains causality: consumer $c$ may compute step $t$ once every producer $p$ that sends it spikes has published all its spikes up to step $t - \lambda_{pc}$, the latest of its steps whose spikes can take effect at step $t$.
With event-only messaging, this rule is the only synchronisation between workers during a sample, apart from waiting for room in a full queue.
With null messaging, record counts give the same guarantee (Section~\ref{sec:messages}).
In particular, there is no global barrier and no shared step counter, and each consumer advances as soon as its own producers allow it.
Fig.~\ref{fig:timeline} compares this with synchronous execution for the groups in Fig.~\ref{fig:model}a.
Because $\lambda_{21} = 1$, the synchronous simulator needs a global barrier after every step, so all three workers are at step 41.
A consumer therefore waits only for the groups that project to it, and it can run up to $\lambda_{pc} - 1$ steps ahead of each producer $p$.

Eva applies this rule to half steps.
A worker first updates its `urgent' neurons, those with a unit-delay synapse into another group, pushes their records to the consumers they reach with unit delay, and publishes the first half of the step.
It then updates its other neurons with cross synapses, pushes the remaining records of the step, and publishes the second half.
Last, it updates the neurons that have only local synapses.
The counter therefore counts half steps: after the first half of step $t$ it is $2t+1$, and after the second half it is $2t+2$.
A worker without urgent neurons publishes only the second half.
To compute step $t$, a consumer with $\lambda_{pc}=1$ waits until the counter reaches $2(t-1)+1$, and a consumer with a larger $\lambda_{pc}$ waits until it reaches $2(t-\lambda_{pc})+2$.
A consumer with $\lambda_{pc}=1$ can therefore start step $t$ while its producer is still updating its other neurons for step $t-1$, because the records of the second half take effect at step $t+1$ at the earliest.
For simplicity, Eq.~\eqref{eq:ready}, Algorithm~\ref{alg:worker} and the examples below count whole steps.

Producer $p$ increases $\ctr_p$ only after it has pushed all its batches for the half step.
It does this with a single atomic store, and consumers read the counter with an acquire load, so a consumer that sees the new value also sees the batches.
A single store thus tells all consumers of $p$ that the half step is complete.
With event-only messaging (Section~\ref{sec:messages}), a step in which no neuron of $G_p$ fires sends nothing through the queues, and the counter alone tells the consumers that the step is done.
Consumers also do not need to read $\ctr_p$ before every step.
Since the counter only increases, a value of $n$ allows the consumer to compute every step up to $n + \lambda_{pc} - 1$, so it can skip reading the counter until it reaches that step.
In Fig.~\ref{fig:model}a, for example, $G_2$ reads $\ctr_1 = 41$ and may then compute steps up to 43 without reading it again.
If a producer and its consumer advance at the same rate, the consumer reads the counter only once every $\lambda_{pc}$ steps.

\paragraph{Spike messages}
Each connection $p \rightarrow c$ is implemented as a bounded, lock-free single-producer, single-consumer queue.
A message records $(k, t, z_k^t)$ corresponding to neuron $k$, the step $t$ at which it was produced, and whether the neuron fired at that step (Section~\ref{sec:messages}).
For each step and each outgoing connection, a producer collects its records into at most two \emph{batches}, one per half of the step.
The urgent batch holds records from neurons with a unit-delay synapse to the consumer; the second holds records from the producer's other neurons that project to that consumer.
Each batch is fixed before the simulation and is never split.

On the consumer side, batches that have arrived but are not yet due wait in a holding list, one for each incoming connection, until step 5 of Algorithm~\ref{alg:worker} adds them to \buf{}.

Each queue is shared by exactly two threads.
Each slot of the queue holds one batch and a sequence number, which together fill a single cache line.
A batch consists of the step $t$ and its records.
Up to 26 records, the most that fit in a 64-byte cache line, are stored in the batch itself, and a larger batch holds a pooled vector of its records instead.
To send a batch, the producer moves it into the next free slot and then writes the slot's sequence number with a release store.
When the consumer sees the new sequence number with an acquire load, it moves the batch into its holding list and advances its read index.
A small batch therefore crosses from one core to another as one cache line.
For a larger batch, only the handle of the vector passes through the queue, and the consumer reads the records where the producer wrote them.

Queues are bounded, so a producer that runs far ahead of a consumer will find its queue full and wait for the consumer to drain it.
This also limits the amount of outstanding data and helps constrain the memory footprint and cache pressure when workers progress at different rates.
Consider two workers that send spikes to each other, so that each is the producer on one queue and the consumer on the other.
If both queues were full and each worker waited until it could push, each would wait for the other to drain a queue, and neither could continue.
In step 4 a worker never waits on a single operation: while it waits for room in an outgoing queue, it keeps draining its incoming queues into the holding lists, so both queues drain and the two workers cannot deadlock.

\paragraph{Implementation details}
$\ctr_p$ occupies a cache line of its own and is written only by producer $p$.
The producer owns the write index of a queue and the consumer the read index.
Each side keeps a private copy of the other's index and refreshes it only when the queue appears full or empty.
Excluding the slot being written or read, every queue operation touches only memory owned by the calling thread.

Rust's ownership system moves a large batch's vector along with the batch, so its records are never copied.
Once the consumer has applied the batch, ownership of the vector returns to the producer through a second queue running in the opposite direction, ready for a later batch.
Each connection's vectors are allocated when the simulator is built.
No memory is therefore allocated during a simulation unless a connection runs out of vectors, in which case the producer allocates a new one, which then stays in circulation.
A worker that makes no progress in the exchange spins briefly, then yields the processor to the operating system, and finally sleeps until a producer wakes it or a short timeout expires.

\subsection{Delay-aware partitioning}
A connection with $\lambda_{pc}=1$ is the tightest constraint, because the consumer cannot run ahead of the producer at all and may have to check the producer's progress at every step.
A single unit-delay synapse between two groups is enough to put their connection in this state. In Fig.~\ref{fig:timeline}, such a synapse from $G_2$ to $G_1$ prevents $G_1$ from running ahead of $G_2$.
The same synapse placed inside a group needs no synchronisation, because the worker writes it into its own buffer.
The assignment of neurons to groups therefore determines how tightly the workers are coupled \cite{nicol1998scalability}.

Delay-aware partitioning chooses the assignments so that unit-delay synapses fall inside groups wherever the balance of load allows it.
After them, it favours the synapses with the next-shortest delays, since the lookahead of a connection is the smallest delay among its synapses.
We use a greedy procedure.
Each neuron $j$ receives a cost $\omega_j$ equal to one plus its number of incoming synapses, as an estimate of the work of simulating it.
The load $L_g$ of group $G_g$ is the sum of the costs of its neurons.
That is $L_g = \sum_{k \in G_g} \left( \omega_k + 1 \right)$.
Neurons are placed one at a time in order of decreasing cost.
The candidate groups for neuron $j$ are those whose load is within a tolerance $\epsilon$ of the smallest load,
\begin{equation}
  \mathcal{E} \;=\; \bigl\{\, g \;:\; L_g \le \min_h L_h + \epsilon \,\bigr\},
  \qquad \epsilon = \sigma\, \bar{\omega} ,
  \label{eq:eligible}
\end{equation}

where $\bar{\omega}$ is the mean neuron cost and $\sigma = 0.25$.
Let $u_{jk} = 1$ if there is a unit-delay synapse from $k$ to $j$ ($W_{jk} \neq 0$ and $d_{jk} = 1$) and $u_{jk} = 0$ otherwise.
Among the candidate groups $g$, the neuron joins the group with the largest affinity
\begin{equation}
  a(j, g) \;=\; \sum_{k \in G_g} \left( u_{jk} + u_{kj} \right) ,
  \label{eq:affinity}
\end{equation}
that is, the number of unit-delay synapses, in either direction, between $j$ and the neurons already in $G_g$.
If several candidates have the same affinity, the neuron joins the one with the smallest load.
Because only groups close to the smallest load are candidates, affinity cannot make the partition unbalanced.

We run the procedure once, before the simulation, and it takes $O(N^2)$ time.
It is a greedy heuristic: each neuron is placed once and never moved, and only unit-delay synapses are taken into account, since they are the ones that limit lookahead to a single step.
As a baseline, we use a contiguous partition, which ignores connectivity and splits the neurons into equal-sized groups of consecutive indices.

\subsection{Null and event-only messaging}
\label{sec:messages}
We consider two different ways of constructing records that a producer sends to its consumer.
Only neurons with at least one cross synapse generate records, and the record of neuron $k$ goes to the set $S_k$ of consumers that own one of its targets.
The two modes we implement are:

\begin{itemize}
    \item \textbf{Null messaging.} At every step the {producer} sends, for each neuron, a record $(k,t,z_k^t)$ to every {consumer} in $S_k$ whether or not the neuron fired.
A record with $z_k^t = 0$ is a null record: like a null message in conservative PDES \cite{chandy1979distributeda}, it carries no event and only states that neuron $k$ sent nothing at step $t$.
The consumer applies the records whose flag is set ($z_k^t = 1$) and discards the null records.
Connection $p \rightarrow c$ thus carries one record per step for every neuron of $G_p$ that projects into $G_c$.

    \item \textbf{Event-only messaging.} The {producer} sends a record only for the neurons that fired, $z_k^t = 1$.
The traffic on a connection is then proportional to the number of spikes that cross it, and a step without such spikes sends nothing \cite{fernandez-musoles2019communication}. The counter \ctr{} is used by the consumer to decide when to progress.

\end{itemize}

In neuromorphic terms, event-only records follow the address-event representation (AER), in which a packet names the neuron that spiked, as in SpiNNaker \cite{furber2014spinnaker}.
Null messaging corresponds to exchanging the spike state of every neuron at every step, as the deep learning libraries do when they pass the spikes of a layer between steps as a dense tensor \cite{eshraghian2023training, fang2023spikingjelly}.

The two modes also differ in how a consumer learns that a step is complete.
With event-only messaging, it learns from the producer's counter, through Eq.~\eqref{eq:ready}.
With null messaging, it counts the records instead.
Each neuron of the producer's group that has a synapse crossing into the consumer's group sends one record per step, except in the refractory steps after a spike the consumer has already received, so the consumer knows how many records each step brings.
Counting costs one addition per batch, since each batch states how many records it holds.
Once the counts of the received batches add up to the expected number, the step is complete, and no counter or end-of-step marker is needed.
As in the Chandy--Misra algorithm, the null records are what allow the consumer to make progress.

The two modes differ in the records built in step 3 of Algorithm~\ref{alg:worker} and in how a consumer waits in step 4, and for the same partition and number of workers they give identical results.
Over the worker counts and partitions we use, event-only messaging sends about 39 times fewer records than null messaging on sMNIST, 13--14 times fewer on SHD and 14--18 times fewer on DVS Gesture.

\section{Results}
\subsection{Networks and tasks}
\label{sec:datasets}
We train a separate recurrent network on each of three classification tasks: sMNIST \cite{lecun1998gradient}, Spiking Heidelberg Digits (SHD) \cite{cramer2022heidelberg} and DVS Gesture \cite{amir2017low}.
On DVS Gesture we leave out the class of other gestures, as in \cite{perez-nieves2021neural}.
The inputs have 81, 140 and 2{,}048 channels, and each sample lasts $T = 840$, 250 and 1{,}000 steps, respectively.
The test sets contain 10{,}000, 2{,}264 and 240 samples.
On sMNIST and DVS Gesture a channel spikes at most once per step, while on SHD it can carry several spikes.

The sMNIST network has 110 leaky and 110 adaptive neurons, and the DVS Gesture network has 128 of each.
The SHD network has 256 ALIF neurons \cite{baronig2025advancing}, which adapt through a current and have no refractory period.
The refractory period on sMNIST is $n_{\mathrm{ref}} = 5$ steps.
On SHD and DVS Gesture, each neuron has its own trained membrane and adaptation time constants.
All networks obey Dale's law, with 75\% of input channels and recurrent neurons excitatory.

Each synapse has a fixed delay.
On sMNIST, input and recurrent delays follow a Poisson distribution with mean 5.5, truncated to 1--10 steps.
On SHD and DVS Gesture, every synapse has a delay of one step.
For the recurrent synapses, this follows the ALIF networks of Baronig et al.~\cite{baronig2025advancing}, in which a spike takes effect at the next step, and we add Deep Rewiring to make the recurrent weights sparse.

We train the weights offline using backpropagation through time with surrogate gradients~\cite{bellec2018long}, and use Deep Rewiring~\cite{bellec2018deep} to maintain sparse connectivity.

\begin{table}[htbp]
\caption{Trained networks at the selected epoch, which has the best test accuracy on sMNIST and the best accuracy on held-out training samples on SHD and DVS Gesture.}
\label{tab:training}
\centering
\renewcommand{\arraystretch}{1.15}
\begin{tabular}{lrrr}
\hline
 & sMNIST & SHD & DVS Gesture \\
\hline
Neurons, $N$ & 220 & 256 & 256 \\
Test accuracy (\%) & 95.58 & 93.95 & 85.42 \\
Firing (\% of steps) & 2.06 & 5.75 & 5.29 \\
Input synapses (\%) & 10.0 & 60.2 & 3.8 \\
Recurrent synapses (\%) & 11.8 & 59.3 & 5.3 \\
Readout synapses (\%) & 31.9 & 70.3 & 10.5 \\
\hline
\end{tabular}
\end{table}

Table~\ref{tab:training} summarises the trained networks.
Recurrent connectivity corresponds to approximately 14, 26 and 151 recurrent targets per neuron on DVS Gesture, sMNIST and SHD, respectively.
The workloads therefore differ in input width, input spike frequency, sample duration and recurrent connectivity density.

\subsection{Simulation}
\label{sec:simulation}

\paragraph{Setup}
All timings are for inference on the test sets.
CPU measurements ran on a dedicated Google Cloud Platform (GCP) sole-tenant node (\texttt{c4d-node-384}) with two 96-core AMD EPYC 9B45 (Turin) processors and simultaneous multithreading switched off.
GPU measurements ran on GCP \texttt{a2-highgpu-1g} virtual machines, each with one NVIDIA A100 GPU (SXM4, 40~GB), with separate machines for PyTorch and mlGeNN.

We compare Eva with NEST~3.8 \cite{Gewaltig2007NEST, nest38}, using neuron models generated with NESTML~9.0 \cite{nestml900}.
Both use the same weights and recurrent delays.
Input delays are one step longer in NEST, where the minimum delay is one step, and we shift its output back by one step to match.
We use $N_{\mathrm{w}} \in \{1,2,4,8,16,32,64,128,192\}$ cores, filled in index order, with each Eva worker pinned to its own core.
NEST runs as one process with $N_{\mathrm{w}}$ OpenMP threads, as $N_{\mathrm{w}}$ single-threaded MPI processes, or as 2 or 4 MPI processes that share the cores equally.

Each simulator runs every test sample five times on SHD and DVS Gesture and three times on sMNIST, and we report the median over these runs of the mean time per sample.
Eva makes one untimed pass first, while NEST repeats each sample before moving to the next.
Network construction and partitioning are not timed.
Eva's time includes resetting the state, delivering the input, the readout and collecting the spikes.
NEST's time covers its \texttt{Run} call, including the input generators and the spike recorder, and excludes \texttt{Prepare}, setting the spike times, resetting the state, the readout and one initial step on SHD.
Eva's slowest pass is within 27\% of its fastest in every configuration.
NEST's repetitions are within 4\% of each other, except on SHD with 2 or 4 processes and with 192 OpenMP threads, where they differ by up to 13 times and some had not settled after five runs.

\begin{figure}[htbp]
    \centering
    \includegraphics[width=\linewidth]{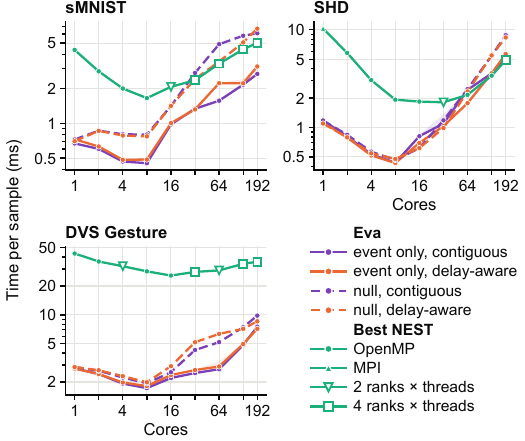}
    \caption{Time per test sample against the number of cores.
      Lines show the median of the passes or repetitions.}
    \label{fig:simulation}
\end{figure}

\paragraph{Correctness}
Every configuration of Eva predicts the same class as a single-threaded reference implementation on every test sample, and repeated passes of a fixed configuration give bit-identical results.
Between configurations, floating-point summation order can differ, which changes a few spikes in about half of the sMNIST configurations and the order of the readout sums on SHD.
With one thread per process, NEST reproduces the reference spike trains exactly on the first ten test samples of each task.
With several threads per process, its accuracy equals Eva's on SHD and DVS Gesture and is one sample lower on sMNIST.
With one thread per MPI process, however, its accuracy over the full test sets changes at some process counts, from 85.42\% to 85.00--86.25\% on DVS Gesture (8, 32 and 64 processes), to 93.82\% on SHD (64), and to 83.49\%, 63.44\% and 62.11\% on sMNIST (16, 32 and 64).
We have not identified the cause, and none of these runs appears in Fig.~\ref{fig:simulation}, Table~\ref{tab:simulation} or the best-configuration speed-ups below.
PyTorch and mlGeNN on the GPU match Eva's accuracy, and their spikes match the reference on the first ten test samples in every configuration.
On SHD, mlGeNN's spikes differ between passes for 1 to 11 of the 2{,}264 samples in each configuration.

\begin{table}[htbp]
\caption{Median time per test sample (ms) for Eva with event-only messaging and delay-aware partitioning, and for NEST with OpenMP threads, with the ratio of the two.}
\label{tab:simulation}
\centering
\renewcommand{\arraystretch}{1.15}
\begin{tabular}{llrrrr}
\hline
 & & \multicolumn{4}{c}{Cores} \\
 & & 1 & 8 & 64 & 192 \\
\hline
sMNIST & Eva & 0.73 & \textbf{0.49} & 2.24 & 3.13 \\
       & NEST & 4.36 & \textbf{1.66} & 4.74 & 12.27 \\
       & Ratio & 6.0$\times$ & 3.4$\times$ & 2.1$\times$ & 3.9$\times$ \\
\hline
SHD    & Eva & 1.12 & \textbf{0.43} & 1.77 & 5.64 \\
       & NEST & 10.86 & \textbf{1.92} & 2.16 & 4.90 \\
       & Ratio & 9.7$\times$ & 4.4$\times$ & 1.2$\times$ & 0.9$\times$ \\
\hline
DVS    & Eva & 2.76 & \textbf{1.81} & 2.90 & 7.17 \\
Gesture& NEST & 43.62 & \textbf{28.45} & 33.40 & 45.47 \\
       & Ratio & 15.8$\times$ & 15.7$\times$ & 11.5$\times$ & 6.3$\times$ \\
\hline
\end{tabular}
\end{table}

\paragraph{Comparison with NEST}
Figure~\ref{fig:simulation} and Table~\ref{tab:simulation} show the results.
With each simulator at its best configuration, Eva is 3.7, 4.2 and 14.9 times faster than NEST on sMNIST, SHD and DVS Gesture.
On one core, where Eva exchanges no messages, it is already 6.0, 9.7 and 15.8 times faster than NEST with OpenMP.
For reference, mlGeNN~2.4 with GeNN~5.5 \cite{yavuz2016genn} takes 0.84, 1.45 and 5.00~ms per sample on one core, using its single-threaded CPU backend and the faster of its two synapse formats, compared with 0.73, 1.12 and 2.76~ms for Eva.
With event-only messaging, NEST overtakes Eva only on SHD, from 64 cores with the contiguous partition and from 128 cores with the delay-aware partition.

\begin{table}[htbp]
\caption{Median time per test sample (ms) on an A100 GPU.
}
\label{tab:gpu}
\centering
\begin{tabular}{llrrrr}
\hline
 & & \multicolumn{4}{c}{Batch size} \\ %
 & & 1 & 16 & 64 & 256 \\ %
\hline
sMNIST & PyTorch & 9.95 & 1.05 & 0.29 & \textbf{0.18} \\ %
       & mlGeNN (Dense) & 12.05 & 1.04 & 0.39 & \textbf{0.13} \\ %
       & mlGeNN (Sparse) & 12.08 & 1.05 & 0.39 & \textbf{0.13} \\ %
\hline
SHD    & PyTorch & 2.59 & 0.42 & 0.11 & \textbf{0.03} \\ %
       & mlGeNN (Dense) & 2.89 & 0.31 & 0.09 & \textbf{0.03} \\ %
       & mlGeNN (Sparse) & 5.60 & 0.67 & 0.27 & \textbf{0.09} \\ %
\hline
DVS    & PyTorch & 9.19 & 1.05 & 0.38 & \textbf{0.18} \\ %
Gesture& mlGeNN (Dense) & 15.88 & 1.49 & 0.64 & \textbf{0.25} \\ %
       & mlGeNN (Sparse) & 52.40 & 6.10 & 2.18 & \textbf{0.74} \\ %
\hline
\end{tabular}
\end{table}

\paragraph{Comparison with GPU simulation}
We run the same networks and test sets in PyTorch~2.9.1 \cite{paszke2019pytorch}, using \texttt{torch.compile} and one CUDA graph for the whole run, and in mlGeNN~2.4.0 with GeNN~5.5.0 \cite{yavuz2016genn}, with shared delay buffers, 16-bit synapse indices and GeNN's per-kernel timers off.
Batch sizes are powers of two, up to 1{,}024 for PyTorch and 512 for mlGeNN, whose CUDA backend accepts at most 1{,}023 samples per batch on this GPU.
Each configuration makes five timed passes over the test set after 100 untimed runs of its first batch.
We pad the last batch with test samples and divide the total time by the number of test samples.
Compilation, uploading the input and resetting the state are not timed.

Table~\ref{tab:gpu} shows the results.
At a batch size of one, Eva's fastest configurations are 22.0, 6.0 and 5.3 times faster than the fastest GPU configuration on sMNIST, SHD and DVS Gesture.
The GPU overtakes Eva at batch sizes of 16 to 64.
At its best batch size, which can be larger than those in the table, it is 6.9, 29.5 and 9.6 times faster than Eva.

On this larger network, mlGeNN is 1.1 times faster than Eva's best time, on 192 cores.

\begin{figure}[htbp]
    \centering
    \includegraphics[width=\linewidth]{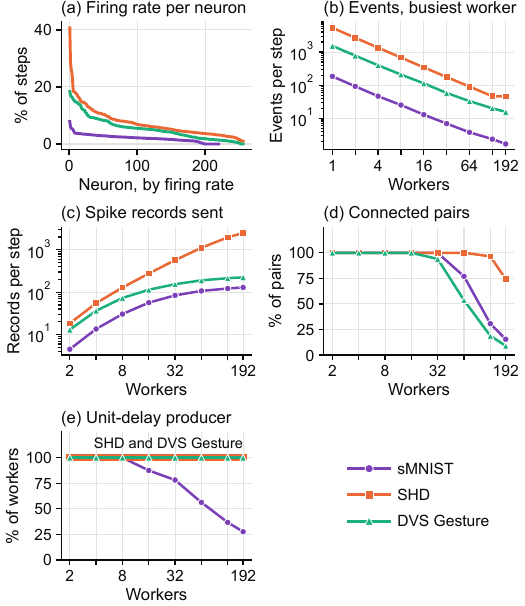}
    \caption{Partitions in Eva, measured over the full test sets.
      (a)~Firing rate of every recurrent neuron, sorted.
      (b)~Synapse events (input and recurrent) per step on the busiest worker.
      (c)~Spike records sent between workers per step, with event-only messaging.
      (d)~Share of ordered worker pairs joined by at least one synapse.
      (e)~Share of workers with at least one unit-delay producer.
Panels (b)--(e) use delay-aware partition.}
    \label{fig:partitions}
\end{figure}

\paragraph{Scaling with the number of cores}
With event-only messaging, Eva is fastest at 4-8 workers on the three tasks. 
Beyond this point, adding workers reduces the work per worker (Fig.~\ref{fig:partitions}b), since our networks are small.
We use uniform connectivity, which creates a dense communication graph, with almost every worker pair connected (Fig.~\ref{fig:partitions}d). 
SHD is most affected, combining the highest firing rates and densest recurrent connectivity, consequently generating the most records and slowdown.

Recurrent delays further limit scaling. On SHD and DVS Gesture, all recurrent synapses have unit delay, preventing workers from advancing ahead of their producers. On sMNIST, unit-delay synapses are rare but spread widely enough that every worker has a unit-delay producer up to eight workers (Fig.~\ref{fig:partitions}e). Even one such producer can hold back a worker, despite longer delays on its other connections. This is the unfavourable case described in the introduction. %

\paragraph{Null and event-only messaging}
Neurons fire on only 2.1--7.2\% of test-set steps on the three tasks (Table~\ref{tab:training} gives the rates over training batches), so most null-messaging records carry no spike.
At 32 workers on sMNIST and DVS Gesture, most connections carry no spike in a step, and event-only messaging is 1.7 to 2.0 times faster.
On SHD, which has more spikes per connection, the two modes are within 10\% of each other at eight workers and null messaging is faster at 16.
At 128 workers, each connection carries few spikes on SHD too, and event-only messaging is 1.5 times faster.
With null messaging, Eva is slower than the fastest NEST variant from 32 cores on sMNIST and from 64 cores on SHD.

\paragraph{Delay-aware partitioning}
On SHD and DVS Gesture every connection has unit lookahead under any partition (Section~\ref{sec:datasets}), so delay-aware partitioning cannot increase it.
On sMNIST, uniform connectivity spreads the few unit-delay synapses over the neuron pairs, and one of them is enough to limit the lookahead of a connection to a single step \cite{lin1990exploiting}.
At 32 workers, the procedure therefore reduces the number of unit-delay connections only from 55 to 45.
Its effect on the time per sample is mixed: with event-only messaging at 64 workers, it takes 27\% less time on SHD and 42\% more on sMNIST.

\section{Conclusion}
Eva replaces global synchronisation with per-connection delay bounds, allowing neuron groups to advance independently while preserving the time-stepped dynamics and causality of synchronous simulation.
On the three classification tasks, its best configurations are 3.7--14.9 times faster than NEST and 5.3--22.0 times faster than the fastest tested GPU configuration at a batch size of one.
But GPU batching provides higher throughput.

The results also show that removing global barriers leaves communication and local dependencies as important scaling constraints.
The small task networks are fastest with 4-8 workers, whereas larger workloads provide enough computation to benefit from more workers.
Event-only messaging reduces traffic at low activity, but unit-delay connections and dense communication graphs limit how independently workers can advance.
Future work will examine networks with more local connectivity and partitioning methods that jointly account for synaptic delays, workload and hardware topology.

\clearpage
\section*{Acknowledgment}
The authors acknowledge the use of resources provided by the Isambard-AI National AI Research Resource (AIRR) \cite{mcintoshsmith2024isambard}.
Isambard-AI is operated by the University of Bristol and is funded by the UK Government's Department for Science, Innovation and Technology (DSIT) via UK Research and Innovation and the Science and Technology Facilities Council [ST/AIRR/I-A-I/1023].
This material is based upon work supported by the Google Cloud Research Credits program with the award GCP555956243.

\bibliographystyle{IEEEtran}
\bibliography{references}

\end{document}